\documentclass[letterpaper]{article} 
\usepackage{aaai2027}  
\usepackage[hyphens]{url}  
\usepackage{graphicx} 
\usepackage{natbib}  
\usepackage{caption} 
\usepackage{algorithm}
\usepackage{algorithmic}
\newtheorem{definition}{Definition}

\newtheorem{theorem}{Theorem}

\usepackage{bm}
\usepackage{subcaption}
\usepackage{amssymb}
\usepackage{amsmath}
\usepackage{multirow}
\usepackage{newfloat}
\usepackage{listings}
\DeclareCaptionStyle{ruled}{labelfont=normalfont,labelsep=colon,strut=off} 
\floatstyle{ruled}
\newfloat{listing}{tb}{lst}{}
\floatname{listing}{Listing}

\usepackage{booktabs}

\title{Dual-Query Graph Memory Learning}
\author{
    Qi Wen\textsuperscript{\rm 1},
    Yingbo Zhou\textsuperscript{\rm 2},
    Nan Zhang\textsuperscript{\rm 1},
    Yutong Ye\textsuperscript{\rm 3},
    Xiang Lian\textsuperscript{\rm 4},
    Mingsong Chen\textsuperscript{\rm 1,3}
}
\affiliations{

    \textsuperscript{\rm 1} MoE Engineering Research Center of SW/HW Co-Design Tech. and App., East China Normal University, China\\
    \textsuperscript{\rm 2} College of Computer Science and Artificial Intelligence, Fudan University, China\\
    \textsuperscript{\rm 3} School of Computer Science and Technology (School of Artificial Intelligence), Zhejiang Sci-Tech University, China\\
    \textsuperscript{\rm 4} Department of Computer Science, Kent State University, Kent, Ohio, USA\\
    qiwen7@stu.ecnu.edu.cn,  mschen@sei.ecnu.edu.cn
}

\begin{document}

\maketitle

\begin{abstract}
Graph self-supervised learning has emerged as an effective paradigm for learning graph representations in label-scarce scenarios.
Existing bootstrapping-based methods typically constrain node-level consistency by aligning the representations of the same node across different augmented views.
However, these methods rarely explicitly model associations between nodes and potential groups, leaving group structure to be induced implicitly by the encoder and graph augmentation process.
Although graph contrastive learning can provide richer relationship supervision, its expensive node interaction costs limit its large-scale graph applications.
To address these limitations, we propose the Dual-Query Graph Memory Learning (DQGML) framework.
DQGML constructs content queries and structure queries based on node representations and structural role statistics, respectively.
The two types of queries are independently retrieved from their respective learnable prototype repositories, and the resulting soft prototype assignments are used to characterize nodes' membership in potential groups.
In this way, DQGML supplements node-level consistency learning with explicit group-level supervision.
Furthermore, prototype retrieval avoids exhaustive node comparisons, achieving efficient and scalable group-aware graph representation learning.
We evaluate DQGML on five real-world graph benchmark datasets for multiple downstream tasks.
Experimental results show that DQGML outperforms the compared methods on most datasets while incurring lower computational and memory overhead, achieving a favorable balance between predictive performance and scalability.
\end{abstract}

\begin{links}
    \link{Code}{https://github.com/Luminous-wq/DQGML}
\end{links}

\section{Introduction}
\begin{figure}[!t]
    \centering
    \includegraphics[width=0.98\linewidth]{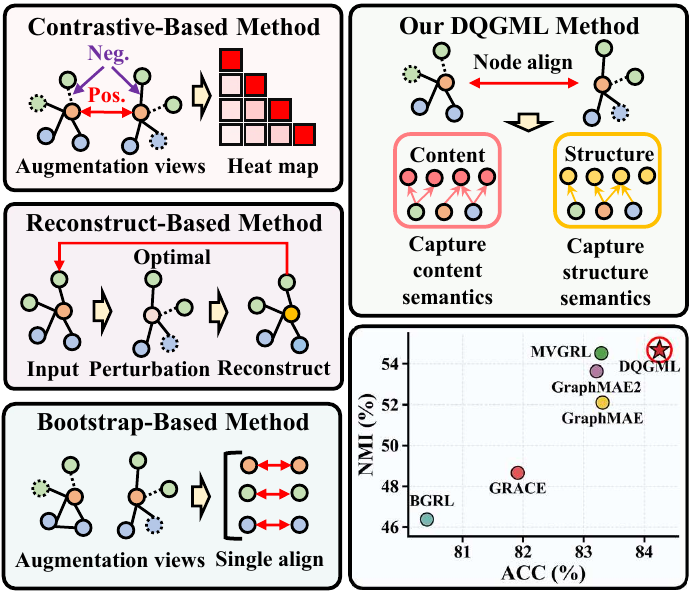}
    \vspace{-1ex}
    \caption{A clear framework for graph self-supervised methods and their performance in node classification and community detection on the Cora dataset.}
    \label{fig:motivation}
    \vspace{-3ex}
\end{figure}

In recent years, graph data has become increasingly prevalent in real-world applications such as social networks~\cite{xiong2025robust, guo2025fgdgnn, wen2025s, wen2026effective}, knowledge graphs~\cite{ao2025lightprof}, and molecular and biological networks~\cite{su2025interpretable, li2025towards, pavlopoulos2011using}. 
A high-quality node representation determines the performance of numerous downstream tasks, including node classification~\cite{zhu2020deep, thakoor2021bootstrapped}, link prediction~\cite{zhang2018link}, and community detection~\cite{chen2017supervised}. Due to the high cost of obtaining graph annotations, graph self-supervised learning (i.e., GSSL) has received widespread attention in recent years. GSSL methods rely on the structure and node attributes of the graph to learn generalized node representations without using any downstream labels. Existing graph self-supervised methods as shown in the left of Figure~\ref{fig:motivation} can be broadly categorized into three types: contrastive methods~\cite{zhu2020deep} that learn representations by discerning the positive and negative relationships between node pairs; reconstruction methods~\cite{hou2022graphmae, hou2023graphmae2} that use the recovery of perturbed node attributes as self-supervised signals; and bootstrapping methods~\cite{thakoor2021bootstrapped} that learn by aligning the representations of the same node under different augmented views. 

Although these objectives differ, they primarily supervise instances or reconstructed features and leave mesoscopic group organization to be induced implicitly by the encoder. As illustrated in the lower right of Figure~\ref{fig:motivation}, strong node classification performance does not necessarily imply equally strong recovery of label-derived clusters. This observation motivates adding an explicit, scalable group-level training signal.


However, effectively integrating group structures into graph self-supervised learning still faces three challenges: \romannumeral1) Modeling relationships based on node pairs requires constructing $O(N^2)$ node similarity relationships, which is difficult to extend to large-scale graphs~\cite{wen2025gcls2,hou2022graphmae}; \romannumeral2) Existing clustering or prototype learning methods lack effective constraints and are prone to prototype collapse~\cite{huang2024efficient}; \romannumeral3) Group structures in graphs are heterogeneous. Content semantic groups and structural role groups describe two complementary types of information, and sharing a single prototype space will cause the two types of semantics to interfere with each other, making it difficult to model them simultaneously.

Therefore, how to collaboratively model the content and structural semantics of a graph while avoiding prototype collapse, and how to integrate these two types of complementary group knowledge into node representation learning, has become a key problem that current graph self-supervised learning urgently needs to solve. To this end, we propose a Dual-Query Graph Memory Learning (DQGML) framework. This framework utilizes content queries and structural queries to construct content prototypes and structural prototypes, respectively, and collaboratively learns two complementary semantics through a dual-memory mechanism, thereby obtaining node representations that possess both semantic discriminative and group-aware capabilities.




The main contributions of this paper are summarized as follows.
\begin{itemize}

\item We propose a novel DQGML framework that explicitly disentangles content and structure semantics via dual prototype memories and a dual-query retrieval mechanism.

\item We design a two-stage prototype learning paradigm with zero-initialized, independent residual feature fusion, achieving stable learning of prototype memory and adaptive fusion of content and structure semantics.

\item Extensive experiments on multiple graph datasets demonstrate that DQGML consistently outperforms state-of-the-art methods across various graph learning tasks.

\end{itemize}

\section{Related Work}

\subsection{Graph Self-Supervised Learning}
Graph Self-Supervised Learning (GSSL) has rapidly advanced as a dominant paradigm for learning informative graph representations without relying on abundant manual labels \cite{DBLP:journals/tkde/WuLTGL23,DBLP:journals/tkde/LiuJPZZXY23}.
Within this domain, bootstrapping-based methods \cite{DBLP:conf/iclr/ThakoorTAADMVV22,DBLP:conf/nips/ZhangWYWY21} have gained significant traction by predicting augmented target views from online views using asymmetrical architectures, while generative paradigms \cite{hou2022graphmae, hou2023graphmae2} explore node feature reconstruction to capture graph patterns.
However, these GSSL frameworks predominantly focus on node-level or local structural consistency, leaving potential community or group associations implicitly induced by the backbone encoder and data augmentation heuristics. 
Although recent prototypical approaches \cite{DBLP:conf/cikm/JingFXCCT22,DBLP:journals/tnn/LinLZHWZZLXL24}over graph-level attempt to incorporate clustering priors, they often fail to disentangle structural roles from semantic content representations. 
To address this limitation, we propose DQGML, which introduces dual-query prototype memories to explicitly model both content and structural group representations.

\subsection{Graph Contrastive Learning}
Graph Contrastive Learning (GCL) leverages mutual information maximization across transformed graph views to provide richer relationship supervision \cite{DBLP:conf/nips/YouCSCWS20,DBLP:conf/kdd/ZhaoWWSH025}.
Classic GCL methods like InfoGraph \cite{DBLP:conf/iclr/SunHV020} and GraphCL \cite{hassani2020contrastive} contrast node-node, node-graph, or graph-graph pairs to capture complex topological dependencies.
Despite their success, standard GCL frameworks suffer from quadratic computational and memory overhead $\mathcal{O}(N^2)$ due to exhaustive pairwise negative sampling, rendering them notoriously difficult to scale to massive real-world graphs.
Although sampling techniques and cluster-based contrastive methods \cite{DBLP:conf/iclr/RobinsonCSJ21,DBLP:conf/icml/XiaWWCL22} have been explored to alleviate this burden, they frequently introduce noisy negative pairs or high memory overhead during batch assignment.
In contrast, DQGML avoids time-consuming node interaction and explicit negative pair construction altogether by utilizing soft prototype retrieval over learnable memory repositories, enabling linear computational efficiency while preserving rich group-aware relational supervision.

\begin{figure*}[!t]
    \centering
    \includegraphics[width=0.85\linewidth]{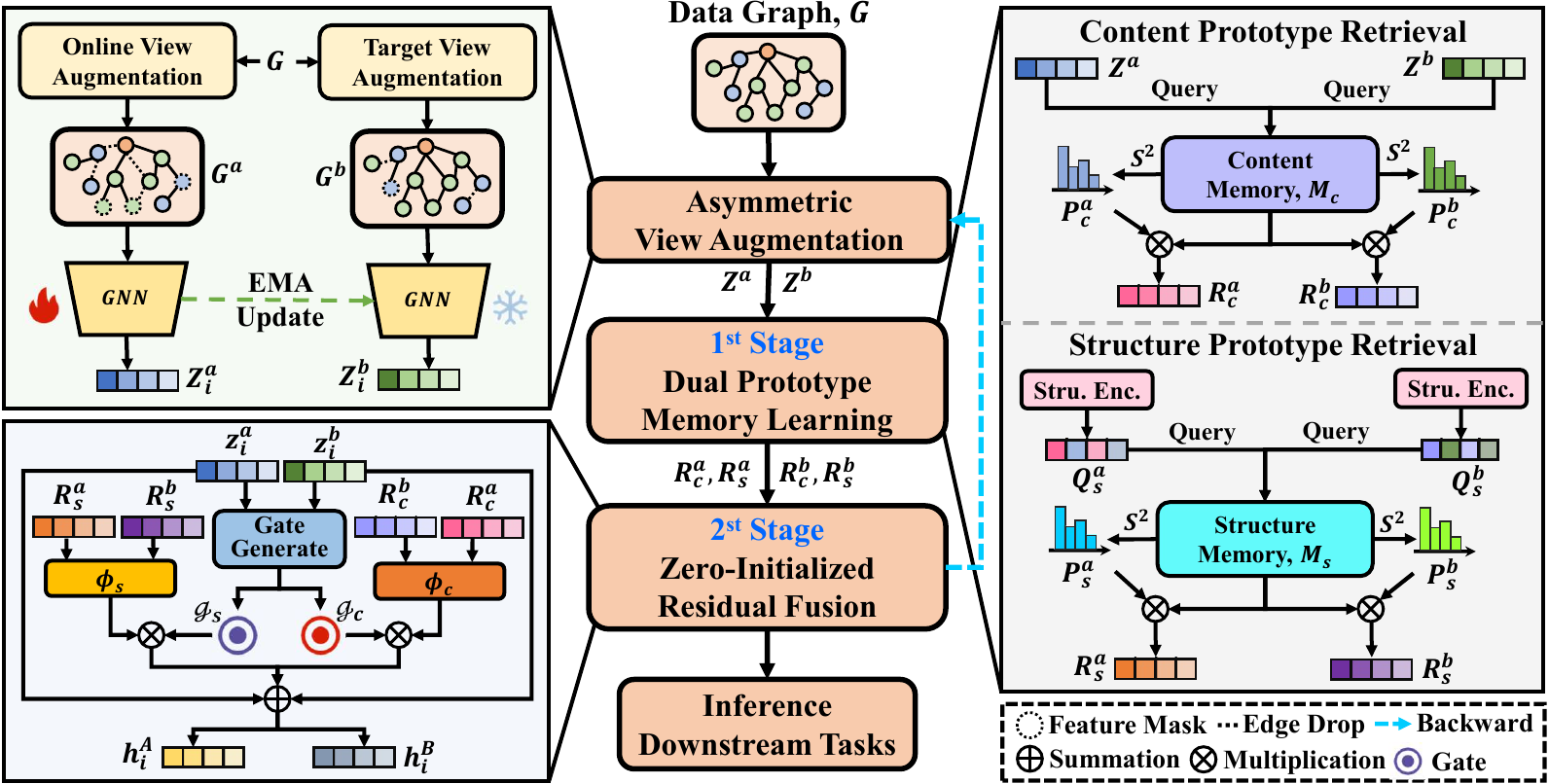}
    \caption{The overall framework of Dual-Query Graph Memory Learning (DQGML).}
    \label{fig:workflow2}
    \vspace{-3ex}
\end{figure*}

\section{Preliminary}

\begin{definition}
    \textbf{(Data Graph, G)} A data graph $G$ is defined as a quadruple $(V(G), E(G), A, X)$, where $V(G) = \{v_1, \dots, v_N\}$ is a set of $N$ nodes and $E(G) = \{e(v_i, v_j) \mid v_i, v_j \in V(G)\}$ is a set of edges.
    The adjacency matrix $A \in \mathbb{R}^{N \times N}$ encodes graph structure ($A_{ij}=1$ if $(v_i,v_j) \in E(G)$, $0$ otherwise), and the attribute matrix $X \in \mathbb{R}^{N \times F}$ encodes node semantics, where each row $x_i \in \mathbb{R}^F$ is the $F$-dimensional feature vector of node $v_i$.
    \label{def:G}
\end{definition}


\section{Methods}


\subsection{Overall Framework}
The overall framework of DQGML, illustrated in Figure~\ref{fig:workflow2}, consists of four three modules: \romannumeral1) asymmetric view augmentation embedding,
\romannumeral2) dual-query prototype learning, and
\romannumeral3) zero-initialized residual fusion.

\subsection{Asymmetric View Augmentation Embedding}
Our Asymmetric View Augmentation module constructs two topology-preserving graph views with different perturbation strengths, yielding a strongly augmented online view $G^a$ and a weakly augmented target view $G^b$. Such asymmetric augmentations encourage robust representation learning while providing stable target guidance.

\noindent \textbf{Asymmetric View Augmentation}
We introduce strong and weak view augmentations into the original graph $G$ to generate an online view $G^a=(V(G^a), E(G^a), X^a, A^a)$ and a target view $G^b=(V(G^a), E(G^B), X^b, A^b)$, thereby encouraging the model to learn representations robust to subtle structural and feature variations. Both views employ the same augmentation operator as follows:
\begin{itemize}
    \item \textit{Feature Masking}: Partially masking the node attribute matrix by zeroing out selected feature dimensions;
    \item \textit{Edge Dropping}: Randomly removing existing edges according to a predefined probability.
\end{itemize}



For scalability on large graphs, both augmented views are constructed from the same sampled computation graph in mini-batch training, ensuring consistent node correspondence while avoiding additional sampling overhead.



\noindent \textbf{Graph Embedding}
We use two GNNs with the same architecture, an online encoder $f_{\theta}$ and a target encoder $f_{\xi}$, to obtain the base representations of the two views:
\begin{gather}
    Z^a = norm_r(f_{\theta}(X^a, A^a)),\notag
    \\
    Z^b = sg[norm_r(f_{\xi}(X^b, A^b))],
    \label{eq:Z}
\end{gather}
where $norm_r(\cdot)$ denotes row-wise $\ell_2$ normalization and $sg[\cdot]$ stops gradients through the target branch.
After the online encoder $f_{\theta}$ parameter $\theta$ update is completed in the $t$-th optimization step, the target encoder is updated by exponential moving average (EMA):
\begin{equation}
    \xi_{t+1}=\beta\xi_t+(1-\beta)\theta_{t+1},
\end{equation}
where $\beta$ is the decay rate, with a default value of 0.996 to ensure training stability.



The embedding module of DQGML is decoupled from specific GNNs, allowing seamless integration with mainstream encoders such as GCN~\cite{kipf2016semi}, GAT~\cite{velivckovic2017graph}, and GraphSAGE~\cite{hamilton2017inductive}, thus adapting to different graph structures and application scenarios.

\subsection{Dual Prototype Memory Learning}


We design two prototype memories (i.e., Content Memory, $M_c \in \mathbb{R}^{K_c\times d}$, and Structure Memory, $M_s \in \mathbb{R}^{K_s\times d}$) to model the content and structure semantics in $G$, respectively. $K_c$ and $K_s$ represent the number of content and structure prototypes. Unless otherwise stated, we set $K_c=K_s=K$ in the experiments.
 
\noindent \textbf{Content and Structure Prototype Retrieval}
We first define content queries and structure queries.
Specifically, the content prototype is directly queried using the view semantic representation of the node:
\begin{equation}
    Q^a_c = Z^a, Q^b_c = Z^b.
\end{equation}
Since the two queries come from different enhanced views, $Q^a_c$ and $Q^b_c$ constitute a cross-view content correspondence.

We construct a view-invariant structural-role query from local scale and global centrality. For each node $v_i$, the corresponding row $\mathbf s_i\in\mathbb R^2$ of the cached matrix $S\in\mathbb R^{N\times2}$:
\begin{equation}
    s_i = std([log(1+d_i), \pi_i]),
    \label{eq:si}
\end{equation}
where $d_i$ represents the node degree, $std(\cdot)$ represents dimension-wise normalization over all nodes, and $\pi_i$ is the scalar PageRank~\cite{page1999pagerank} score:
\begin{equation}
    \pi
=\alpha T^\top\pi
+\frac{1-\alpha}{N}\mathbf 1, 
 T_{ij}=\frac{A_{ij}}{\max(d_i,1)},
\end{equation}
where $\alpha$ is the damping factor of PageRank and is set to 0.85, and $P$ is the transition probability matrix. 
Note that, unlike standard PageRank, we let the zero-degree rows remain zero, and no dangling-mass redistribution is applied. Degree and PageRank are computed once on the original graph and cached, so this branch is a stable structural reference rather than a second augmentation-derived topology view. A shared two-layer MLP $r_\rho$ maps the descriptors to the prototype space:

\begin{equation}
    Q^a_s = norm_r(r_\rho(S)), Q^b_s =sg[ norm_r(r_\rho(S))].
    \label{eq:QS}
\end{equation}

We normalize the prototype line by line before each use:
\begin{equation}
    \widetilde{M}_u = norm_r(M_u),
 u\in\{c,s\}.
\end{equation}
For the online encoder branch, the retrieval assignment and memory response based on retrieval temperature $\tau_r$ are as follows:
\begin{gather}
    P^a_u = S^2(Q_u^a,\widetilde{M}_u) = softmax(Q_u^a\widetilde{M}_u^\top/\tau_r), \label{eq:PA}
    \\R^A_u = P^A_u\widetilde{M}_u, u\in\{c,s\}.
    \label{eq:r}
\end{gather}
The target branch analogously retrieves from the EMA bank $\widetilde{\bar M}_u$. Prototype prediction uses a student temperature $\tau_s$:
\begin{equation}
\Pi_u^a=softmax(Q_u^a\widetilde M_u^\top/\tau_s).
\label{eq:student_assignment}
\end{equation}
Thus $\tau_r$, $\tau_s$, and the Sinkhorn entropy coefficient $\varepsilon$ control retrieval, student prediction, and target balancing, respectively. The role MLP $r_\rho$ is shared by the online and stop-gradient target computations and has no separate EMA copy.

\subsection{Zero-Initialized Residual Fusion}

We fuse the retrieved memory responses into the base representation using a gated residual fusion processor. 
For a mini-batch containing $B$ nodes, the gate network generates two node-level gate vectors:
\begin{equation}
    [\mathbf g_c,\mathbf g_s]
=\sigma(Z^v W_g^v+b_g^v),
\end{equation}
where $\mathbf g_c,\mathbf g_s\in(0,1)^{B\times 1}$, $\sigma$ is the sigmoid. The gates are independent and are not constrained to sum to one.
After broadcasting each scalar gate to all feature dimensions, the fused representation is as follows:
\begin{gather}
     H=Z
+\mathbf g_c\odot\phi_c(R_c)
+\mathbf g_s\odot\phi_s(R_s),
\end{gather}
where $\phi_u(R)=R W_u+b_u$ for $u\in\{c,s\}$. The weights and biases of the two residual projections $\phi_c,\phi_s$ are initialized to zero. Therefore, at the start of training we have:
$H^a = Z^a, H^b=Z^b.$
In this way, the memory branches learn stably from zero residuals. After each online update, the target fusion module performs an EMA update.

\subsection{Loss Optimization}

To jointly optimize node representation learning and dual prototype memory, we design a joint optimization objective. 
The overall loss $\mathcal{L}$ is defined as:
\begin{equation}
    \mathcal{L} = \mathcal{L}_{rep}+\lambda_p\mathcal{L}_{proto}+\lambda_b\mathcal{L}_{bal}+\lambda_o\mathcal{L}_{orth},
    \label{eq:L}
\end{equation}
where $\lambda_p$, $\lambda_b$ and $\lambda_o$ are the weighting coefficients of each loss term.

\subsubsection{Dual-head Representation Learning}
Inspired by BGRL~\cite{thakoor2021bootstrapped}, we design a dual-head representation learning module to simultaneously optimize node content semantics and structural augmentation semantic representations.
We first define the cosine regression distance under no negative samples:
\begin{equation}
    \mathcal D(\mathbf U,\mathbf V)
    =2-\frac{2}{B}\sum_{i=1}^{B}
    \frac{\mathbf u_i^\top\mathbf v_i}
    {\lVert\mathbf u_i\rVert_2\lVert\mathbf v_i\rVert_2}.
\end{equation}
Here, $B$ is the number of aligned nodes (i.e., a batch) used by the loss function, and $B=N$ during full graph training.
We build an online prediction head on the base representation $Z$ and the memory-enhanced representation $H$, respectively. Then, we have bootstrapping losses:
\begin{equation}
    \mathcal L_z
    =\mathcal D\!\left(
    p_z(Z^a),\operatorname{sg}[Z^b]
    \right),
    \mathcal L_h
    =\mathcal D\!\left(
    p_h(H^a),\operatorname{sg}[H^b]
    \right).
    \label{eq:LzLh}
\end{equation}
Both predictors $p_z$ and $p_h$ are two-layer MLP structures, and backpropagation only applies to the online branch.
Base Eq.~\ref{eq:LzLh}, the dual-head representation loss is:
\begin{equation}
    \mathcal{L}_{rep} = \mathcal L_z+\lambda_h\mathcal L_h,
\end{equation}
where $\lambda_h$ is the fusion weight.

\subsubsection{Balanced Dual-Prototype Learning}
To simultaneously learn prototype representations with both community and structural semantics, we propose a Balanced Dual-Prototype Learning framework. 
We first generate prototype assignments that satisfy global equilibrium constraints using a target branch, and then predict these assignments using an online branch, thus providing stable and balanced supervision signals for both types of prototype memories. The entire process includes two steps: Balanced Prototype Assignment and Dual-Prototype Prediction.

\noindent \textbf{Balanced Prototype Assignment}
For any prototype memory $M_u, u\in\{c, s\}$, we first calculate the similarity between the target branch query representation and the corresponding EMA prototype $\widetilde{\bar{\mathbf M}}_u$:
\begin{equation}
\mathbf S_u^b
=\mathbf Q_u^b\widetilde{\bar{\mathbf M}}_u^\top
\in\mathbb R^{B\times K}.
\end{equation}
Directly using the similarity distribution as the supervision target can easily lead to a minority of prototypes dominating the assignment, weakening prototype diversity. Therefore, we introduce entropy-regularized optimal transport to construct the target prototype assignment:

\begin{equation}
\begin{aligned}
\mathbf T_u^b
=\arg\max_{\mathbf T\ge0}\;&
\langle\mathbf T,\mathbf S_u^b\rangle_F
+\varepsilon\mathcal H(\mathbf T) \\
\text{s.t.}\;&
\mathbf T\mathbf1_K=\mathbf1_B,\;
\mathbf T^\top\mathbf1_B=\frac{B}{K}\mathbf1_K,
\end{aligned}
\label{eq:T}
\end{equation}
where the entropy is given by:
\begin{gather}
    \mathcal H(\mathbf T)
=-\sum_{i=1}^{B}\sum_{k=1}^{K}T_{ik}\log T_{ik}.
\end{gather}

The row constraint makes each row a distribution, while the column constraint encourages approximately uniform batch-level mass. We approximately solve Eq.~(\ref{eq:T}) with a numerically stable log-domain Sinkhorn algorithm~\cite{cuturi2013sinkhorn}.




\noindent \textbf{Dual-Prototype Prediction}
After obtaining the target assignment, we use the balanced prototype assignment obtained from Eq.~\ref{eq:T} as the supervision target to construct a cross-view prototype prediction loss. For content queries, this is cross-view prediction, and for structure queries, it is fixed-topology-conditioned self-distillation because both branches share the same cached descriptor and live role encoder.
\begin{equation}
    \operatorname{CE}_u^{a\rightarrow b}
=-\frac{1}{B}\sum_{i=1}^{B}\sum_{k=1}^{K}
T_{u,ik}^b\log P_{u,ik}^a.
\end{equation}
The final dual-prototype objective is the average of the two branches, normalized to $\log K$:
\begin{equation}
\mathcal L_{\mathrm{proto}}
=(
\operatorname{CE}_c^{a\rightarrow b}
+\operatorname{CE}_s^{a\rightarrow b}
)/(2\log K).
\label{eq:Proto}
\end{equation}
By balancing prototype assignment with dual prototype prediction, the model can learn more stable and discriminative prototype representations in two semantic spaces.

\subsubsection{Prototype Space Regularization}
Relying solely on prototype prediction is insufficient to guarantee good diversity and complementarity in prototype representations. Therefore, we further propose two complementary regularization strategies to constrain prototype assignment and prototype space, respectively.

\noindent \textbf{Mutual-information Assignment Regularization}
Although Eq.~\ref{eq:Proto} can generate balanced target prototype assignments, it only applies to the target branch and does not directly constrain the retrieval distribution of online branches. 
Therefore, we further maximize the mutual information between nodes and prototype indices to improve the diversity of prototype assignments.

For the assignment obtained from online retrieval $P\in[0,1]^{B\times K}$, we calculate the mutual information estimate between the node and the prototype as follows:
\begin{equation}
    \widehat I(I;C)
=H(\bar{P})
-\frac{1}{B}\sum_{i=1}^{B}H(P_i),
\end{equation}
where $\bar{P}$ is the average distribution of the batch. 
Next, we construct a normalized collapse-resistant loss using normalized mutual information:
\begin{equation}
   \ell_{\mathrm{NMI}}(P)
=1-
(
\operatorname{clip}(
\widehat I(I;C),0,\log K
)
)/(\log K).
\end{equation}
Finally, we obtain the dual prototype regularized loss.
\begin{equation}
    \mathcal L_{\mathrm{bal}}
=\frac{1}{2}\left[
\ell_{\mathrm{NMI}}(P_c^a)
+\ell_{\mathrm{NMI}}(P_s^a)
\right].
\label{eq:bal}
\end{equation}

\noindent \textbf{Cross-memory Orthogonality}
Content prototypes and structural prototypes model graph semantics at different levels. If the two types of prototypes learn highly similar representations, the benefits of the dual-prototype design will be reduced.
Therefore, we further constrain the cross-spatial correlation between the two prototypes. Specifically, we use orthogonal regularization loss for optimization:
\begin{equation}
    \mathcal{L}_{orth} =\frac{1}{K^2}\lVert\widetilde{\mathbf M}_c
\widetilde{\mathbf M}_s^\top\rVert_F^2.
\label{eq:orth}
\end{equation}

\subsection{Model Training and Complexity Analysis}

Due to space limitations, the training pseudocode (Algorithm~1), implementation details, and the complexity analysis are detailed in Appendix~A. The overall time complexity of full-graph training is $O(2\mathcal C_{\mathrm{GNN}}+NKd+Nd^2+K^2d)$.

\subsection{Downstream Tasks and Inference Optimization}


After pre-training, the online branch is evaluated on the unaugmented graph $G$. The EMA target modules and the two online predictors are discarded. 
The online encoder, role encoder, prototype memories, and fusion module produce frozen downstream embeddings.

\subsection{Theoretical Analysis}

\begin{theorem}[Prototype-level InfoMax]
\label{thm:proto_information}
At a fixed EMA-teacher step, let $C_u$ be the target prototype variable,
$Q_u^a$ the online query, and $\bar{\mathbf t}_u$ the marginal
Sinkhorn assignment for $u\in\{c,s\}$. Then
\begin{gather}
\frac{\sum_{u\in\{c,s\}} I(C_u;Q_u^a)}{2\log K}
\ge
1-\mathcal L_{\mathrm{proto}}-\Delta_{\mathrm{SK}},
\\
\Delta_{\mathrm{SK}}
=(
\sum_{u}D_{\mathrm{KL}}
(\bar{\mathbf t}_u\|\mathbf u_K))/(
{2\log K}),
\label{eq:compact_mi}
\end{gather}
where $\mathbf u_K$ is the uniform distribution. Hence,
$\Delta_{\mathrm{SK}}=0$ under exact balanced assignments. Moreover,
the Shannon-form balancing loss satisfies
$\mathcal L_{\mathrm{bal}}^{\mathrm{Sh}}
=1-[I(J;A_c)+I(J;A_s)]/(2\log K)$.
\end{theorem}



Theorem~\ref{thm:proto_information} concerns mutual information in model-induced prototype codes, not ground-truth labels or communities. Prototype prediction increases the stated lower bound, while balanced assignment and $\mathcal L_{bal}$ discourage node-independent collapse. The finite Sinkhorn error is explicitly retained through $\Delta_{\mathrm{SK}}$. \textbf{Due to space limitations, we provide all detailed proofs in Appendix~C.}




\begin{table}[t]
\begin{center}
\resizebox{\linewidth}{!}{
\begin{tabular}{|l||l||c||c||c||c|}
\hline
\textbf{Name} & \textbf{Type} & $\bm{|V(G)|}$ & $\bm{|E(G)|}$ & $\bm{|F|}$ & $\textbf{Classes}$ \\
\hline
\multicolumn{6}{c}{\textbf{Node Classification \& Community Detection}} \\
\hline
    $Cora$ & Citation & 2,708 & 10,556 & 	
1,433 & 7 \\\hline
    $CiteSeer$ & Citation & 3,327 & 9,104 & 3,703 & 6 \\\hline
    $PubMed$ & Citation & 19,717 & 88,648 & 500 & 3 \\\hline
    $DBLP$ & Coauthor & 17,716 & 105,734 & 	
1,639 & 4 \\\hline
    $Ogbn\text{-}products$ & Product & 2,449,029 & 61,859,140 & 100 & 47 \\\hline
\end{tabular}
}
\vspace{-1ex}
\caption{Statistics of the Tested Real-World Graph Datasets.}
\label{tab:datasets}
\vspace{-4ex}
\end{center}
\end{table}

\begin{table*}[t]
    \centering
    \resizebox{\linewidth}{!}{
    \begin{tabular}{c c | c c | c c c c c c c}
    \toprule
    {\bf Dataset} & {\bf Metric} & {\bf GCN} & {\bf GAT} & {\bf MVGRL} & {\bf GRACE} & {\bf BGRL} & {\bf GraphMAE} & {\bf GraphMAE2} & {\bf PGCL} & {\bf DQGML} \\
    \midrule

    \multirow{4}{*}{{\bf Cora}}
    & ACC & 81.50 & 80.30 & 83.29$\pm$0.30 & 81.91$\pm$0.41 & 80.41$\pm$0.97 & \underline{83.31$\pm$0.99} & 83.21$\pm$0.70 & 78.42$\pm$0.17 & \textbf{84.25$\pm$0.89} \\
    & MF1 & 80.67 & 79.44 & 81.92$\pm$0.56 & 80.34$\pm$0.40 & 79.09$\pm$0.83 & \underline{82.10$\pm$0.70} & 82.04$\pm$0.55 & 77.21$\pm$0.25 & \textbf{82.94$\pm$0.49} \\
    & NMI & 45.76$\pm$0.04 & 56.48$\pm$0.01 & \underline{54.52$\pm$0.04} & 48.66$\pm$0.87 & 46.38$\pm$1.23 & 52.11$\pm$0.33 & 53.63$\pm$0.05 & 45.79$\pm$0.16 & \textbf{54.68$\pm$0.78} \\
    & ARI & 33.68$\pm$0.21 & 56.72$\pm$0.01 & \underline{44.00$\pm$0.02} & 42.74$\pm$0.35 & 40.64$\pm$1.35 & 43.80$\pm$0.65 & 43.48$\pm$0.12 & 37.45$\pm$0.84 &\textbf{50.02$\pm$1.66} \\
    \midrule

    \multirow{4}{*}{{\bf CiteSeer}}
    & ACC & 69.20 & 65.20 & 72.06$\pm$0.09 & 69.58$\pm$0.54 & 61.59$\pm$1.99 & 72.07$\pm$0.45 & \underline{72.18$\pm$0.64} & 63.16$\pm$1.34 &\textbf{72.29$\pm$0.82} \\
    & MF1 & 66.52 & 59.84 & \underline{64.83$\pm$0.25} & 62.62$\pm$1.60 & 55.71$\pm$1.41 & 63.54$\pm$1.68 & 64.27$\pm$1.79 & 56.18$\pm$2.32 & \textbf{65.26$\pm$1.25} \\
    & NMI & 37.92$\pm$0.11 & 34.78$\pm$0.13 & \underline{34.07$\pm$0.02} & 33.68$\pm$0.60 & 22.35$\pm$0.16 & 32.46$\pm$0.09 & 32.31$\pm$0.03 &21.84$\pm$0.37 & \textbf{36.76$\pm$0.10} \\
    & ARI & 38.78$\pm$0.15 & 34.20$\pm$0.08 & 33.43$\pm$0.03 & 32.15$\pm$0.59 & 20.25$\pm$0.38 & 33.83$\pm$0.14 & \underline{33.47$\pm$0.03} &19.60$\pm$1.53 & \textbf{33.52$\pm$0.23} \\
    \midrule

    \multirow{4}{*}{{\bf PubMed}}
    & ACC & 79.40 & 77.30 & 82.91$\pm$0.07 & \underline{84.44$\pm$0.39} &82.16$\pm$0.16 & \textbf{84.70$\pm$0.06} & 82.58$\pm$0.20 & 83.32$\pm$0.31 & 84.07$\pm$0.24 \\
    & MF1 & 79.06 & 76.75 & 82.47$\pm$0.05 & \underline{84.07$\pm$0.36} & \textbf{84.27$\pm$0.08} & 82.06$\pm$0.22 & 82.72$\pm$0.33 &81.65$\pm$0.23 & 83.51$\pm$0.25 \\
    & NMI & 35.88$\pm$0.01 & 34.37$\pm$0.01 & 26.09$\pm$0.01 & \underline{24.63$\pm$0.03} & 24.53$\pm$0.01 & 23.25$\pm$0.01 & 22.68$\pm$0.01 & 22.00$\pm$0.01 & \textbf{26.24$\pm$0.01} \\
    & ARI & 38.72$\pm$0.01 & 38.10$\pm$0.01 & 25.15$\pm$0.01 & \underline{22.70$\pm$0.04} & 23.54$\pm$0.01 & 21.37$\pm$0.01 & 20.71$\pm$0.01 & 19.90$\pm$0.01 & \textbf{25.57$\pm$0.01} \\
    \midrule

    \multirow{4}{*}{{\bf DBLP}}
    & ACC & 83.83 & 83.74 & 83.09$\pm$0.30 & 83.15$\pm$0.19 & 80.27$\pm$0.24 & \underline{83.86$\pm$0.25} & 83.70$\pm$0.21 &83.61$\pm$0.23 & \textbf{84.12$\pm$0.19} \\
    & MF1 & 78.52 & 79.89 & 79.28$\pm$0.66 & 78.35$\pm$0.16 & 74.40$\pm$0.84 & \textbf{79.74$\pm$0.43} & 79.43$\pm$0.23 & 79.12$\pm$0.56& \underline{79.49$\pm$0.46} \\
    & NMI & 46.52$\pm$0.01 & 53.16$\pm$0.01 & 39.16$\pm$0.01 & 24.21$\pm$0.22 & 25.94$\pm$0.03 & 39.40$\pm$0.01 & 35.30$\pm$0.01 & \underline{39.93$\pm$0.90} & \textbf{40.26$\pm$0.01} \\
    & ARI & 42.48$\pm$0.01 & 60.13$\pm$0.01 & 34.90$\pm$0.01 & 22.34$\pm$0.04 & 23.78$\pm$0.02 & \underline{40.36$\pm$0.01} & 32.36$\pm$0.04 &39.90$\pm$0.82 & \textbf{43.39$\pm$0.04} \\
    \midrule

    \multirow{4}{*}{{\bf Ogbn-products}}
    & ACC & 75.64$\pm$0.21 & 86.83$\pm$0.32 & -- & -- & 71.27$\pm$0.81 &  67.76$\pm$0.30 & \underline{71.85$\pm$0.53} & --& \textbf{73.60$\pm$0.27} \\
    & MF1 & 35.65$\pm$0.20 & 49.01$\pm$0.25 & -- & -- & 29.01$\pm$0.96 & \underline{30.08$\pm$0.26} & 29.87$\pm$0.46 & --& \textbf{35.61$\pm$0.38} \\
    & NMI & 35.30$\pm$0.33 & 37.38$\pm$0.37 & -- & -- & \underline{43.44$\pm$0.34} & 40.54$\pm$0.29 & 14.06$\pm$0.36 & --& \textbf{47.38$\pm$0.16} \\
    & ARI & 8.71$\pm$0.32 & 12.88$\pm$0.85 & -- & -- & 9.35$\pm$0.46 & \underline{12.69$\pm$0.17} & 3.67$\pm$0.14 & --& \textbf{14.97$\pm$0.13} \\
    \bottomrule
    \end{tabular}}
    \vspace{-1ex}
    \caption{Results of unsupervised representation learning. ACC and MF1 denote node classification performance, while NMI and ARI denote community detection performance. 
    The best results are highlighted in \textbf{bold}, and the second-best results are highlighted in \underline{underline}. We use ``--'' to indicate an out-of-memory error.}
    \label{tab:1}
    \vspace{-3ex}
\end{table*}

\section{Experiments}
In this section, we report the effectiveness and efficiency of our proposed DQGML approach on real-world graph datasets by answering the following three research questions (RQs).
\begin{itemize}
    \item {\bf RQ1 (Superiority of DQGML)}: What are the advantages of DQGML compared with state-of-the-art methods?
    \item {\bf RQ2 (Scalability of DQGML)}: How efficiently does DQGML scale when applied to large-scale graphs?
    \item {\bf RQ3 (Applicability of DQGML)}: How robust is DQGML to variations in key hyperparameter settings?
\end{itemize}

\subsection{Experimental Settings}
\noindent \textbf{Datasets and Baselines}
We use five publicly available real-world graph datasets to evaluate the effectiveness of our DQGML method on node classification and community detection tasks.
We follow the splits of the public datasets as in~\cite{zhu2020deep}.
Table~\ref{tab:datasets} lists the dataset details.
In the experiments, we compare our method with eight baselines, including supervised learning GCN~\cite{kipf2016semi} and GAT~\cite{velivckovic2017graph}, and self-supervised learning MVGRL~\cite{hassani2020contrastive}, GRACE~\cite{zhu2020deep}, BGRL~\cite{thakoor2021bootstrapped}, GraphMAE~\cite{hou2022graphmae}, GraphMAE2~\cite{hou2023graphmae2} and PGCL~\cite{DBLP:journals/tnn/LinLZHWZZLXL24}.
We adapt PGCL to node-level tasks by treating each node representation as a graph instance.
We evaluate node classification tasks using \textbf{Accuracy} (ACC) and \textbf{Macro F1 score} (MF1), while we assess community detection using \textbf{Normalized Mutual Information} (NMI) and \textbf{Adjusted Rand Index} (ARI). Higher values for all these metrics indicate better performance.
For node classification, a Logistic Regression probe selects $C\in\{0.01,0.1,0.3,1,3,10,30\}$ on validation data only and uses at most 3000 iterations. For community detection, K-means uses the number of dataset classes, 20 evaluation runs, and \texttt{n\_init}=20. 

\noindent \textbf{Default Parameters} 
Due to space limitations, we detail only the hyperparameters for Cora; complete details for other datasets are in Appendix~B. 
On Cora, we trained a two-layer GAT model using the AdamW optimizer (learning rate 1e-3, weight decay 1e-5, cosine decay) and EMA decay of 0.996 for 250 epochs. The core hyperparameter settings included: $K_c=K_s=32$, temperatures $\tau_r=0.3$ and $\tau_s=0.2$, Sinkhorn error $\varepsilon=0.05$ (10 iterations), and loss weights $(\lambda_h,\lambda_p,\lambda_b,\lambda_o)=(0.5,0.03,0.05,0.005)$. The edge dropout rate and feature masking rate for views $G^a$ and $G^b$ were set to $0.2$ and $0.1$, respectively. We averaged all experiments over 5 model seeds and calculated the sample standard deviation.

We ran all experiments on a PC equipped with an NVIDIA RTX PRO 6000 GPU with 96 GB of memory and an Intel Core i9-14900K with 192GB of RAM.

\subsection{Overall Performance and Prototype Analysis -- RQ1}

\noindent \textbf{Overall Performance}
Table~\ref{tab:1} compares DQGML with seven baselines
on node classification and community detection tasks. Overall, DQGML remains competitive across datasets of different scales and both downstream tasks, with particularly clear advantages in preserving community structure.

For node classification, DQGML achieves the best or near-best performance on Cora, CiteSeer, DBLP, and ogbn-products. On Cora, its ACC and MF1 reach 84.25\% and 82.94\%, improving over the best unsupervised baseline by 0.94 and 0.84 percentage points. On the large-scale ogbn-products dataset with 60 million edges, DQGML obtains 73.60\% ACC and 35.61\% MF1, with gains of 1.75 and 5.53 percentage points. The larger MF1 improvement suggests that DQGML not only improves overall accuracy but also enhances robustness under class imbalance.

DQGML shows stronger advantages in community detection. Compared with the best unsupervised baseline for each metric, it improves ARI by 6.02 percentage points on Cora, NMI by 2.69 points on CiteSeer, and NMI/ARI by 0.33 and 3.03 points on DBLP. On ogbn-products, its NMI and ARI reach 47.38\% and 14.97\%, improving by 3.94 and 2.28 points, respectively. These results indicate that DQGML learns discriminative node representations while better preserving group-level structures. 
Compared to PGCL, which relies solely on graph prototype contrastive learning, the dual prototype memory mechanism combines instance-level self-supervision with dual prototype community-level guidance, enhancing the community-aware representation learning ability while maintaining node semantic consistency.

\begin{figure}[!t]
    \centering
    \begin{subfigure}[b]{0.77\linewidth}
        \centering
        \includegraphics[width=\linewidth]{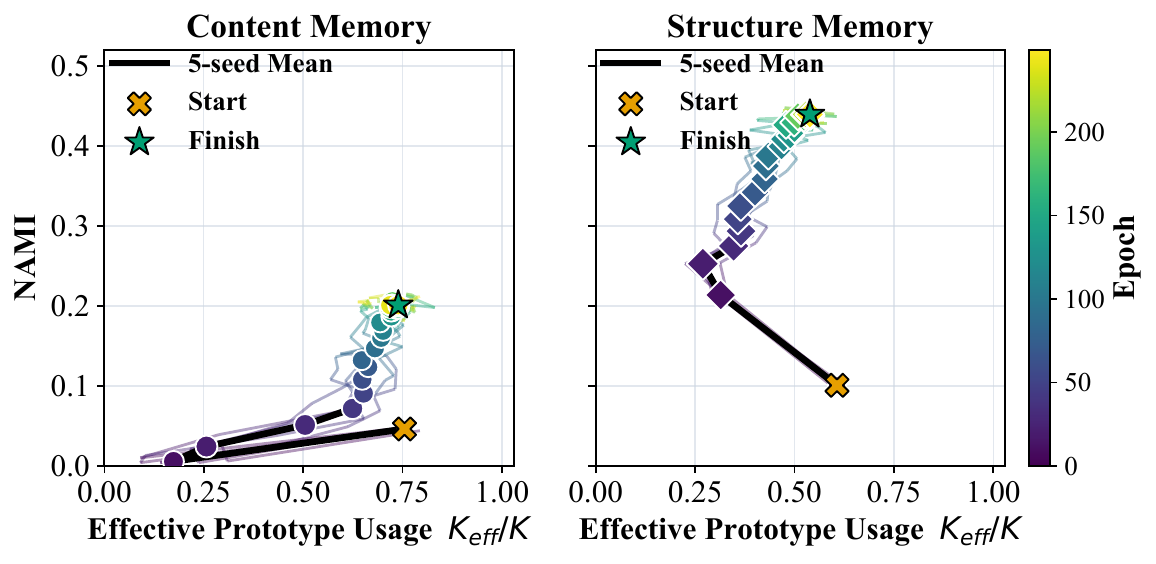}
        \vspace{-3ex}
        \caption{Prototype health phase portrait.}
        \label{fig:health}
    \end{subfigure}
    \\
    \begin{subfigure}[b]{0.99\linewidth}
        \centering
        \includegraphics[width=\linewidth]{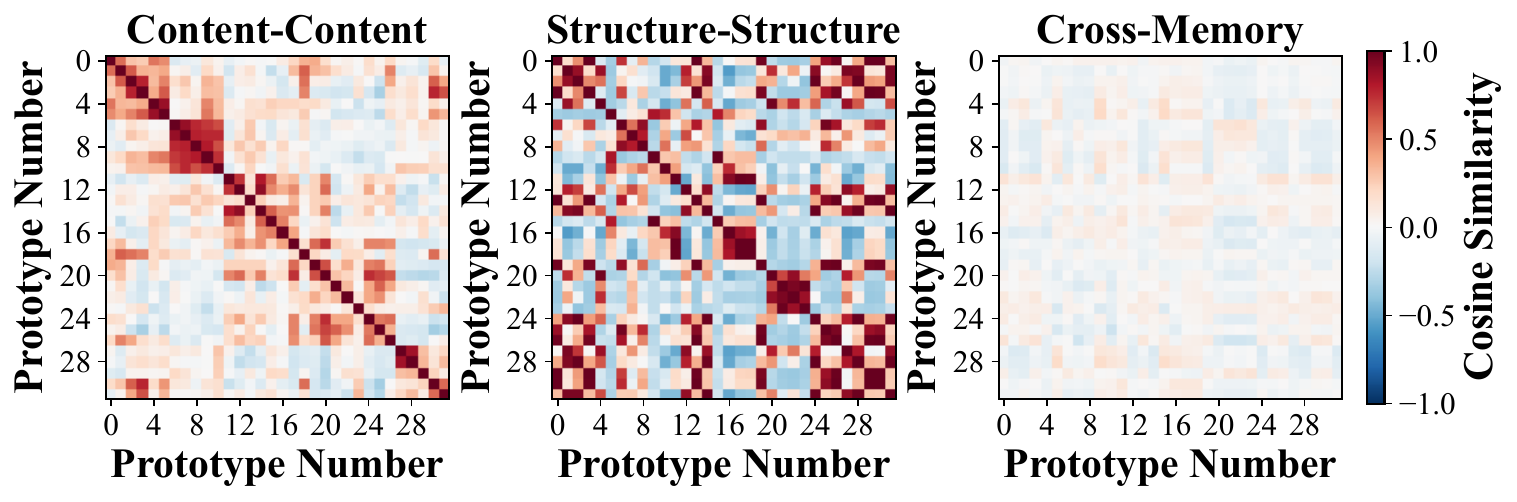}
        \vspace{-3ex}
        \caption{Prototype memory geometric similarity heatmap.}
        \label{fig:cross}
    \end{subfigure}
    \vspace{-2ex}
    \caption{Case study of Cora prototype analysis.}
    \label{fig:combined_cora}
    \vspace{-4ex}
\end{figure}

\noindent \textbf{Prototype Analysis}
To analyze the training behavior of dual-prototype memory, Figure~\ref{fig:health} reports prototype health trajectories on Cora over five random seeds. 
The horizontal axis $K_{\mathrm{eff}}/K$ denotes the effective prototype utilization rate based on hard assignments, where larger values indicate more balanced usage. 
The vertical axis denotes normalized assignment mutual information (NAMI), measuring determinism and diversity of prototype assignments. T
he trajectories change rapidly at early epochs and then converge to a stable region, showing good training stability. 
The results show that neither memory collapses. Content memory uses more effective prototypes, while structural memory has more deterministic assignments, indicating that two memories capture semantic information and structural patterns in a complementary way.

Figure~\ref{fig:cross} further examines the geometric relation between two prototype types through a heatmap. Both content and structural prototypes show clear block clustering, suggesting stable internal organization. Meanwhile, the overall cross-prototype similarity is low, indicating that the two memories learn different representational directions. This supports the intuition that content prototypes mainly model node semantics, whereas structural prototypes focus more on topological roles. Their complementarity helps improve performance on both node classification and community detection.

\begin{table}[!h]
  \centering
  \resizebox{\linewidth}{!}{
  \begin{tabular}{c *{4}{c}}
    \toprule
    \multirow{2}{*}{\textbf{Method}} & \multicolumn{2}{c}{\textbf{Training Cost}} & \textbf{Inference Cost} & \textbf{Training Time} \\
    \cmidrule(lr){2-3} \cmidrule(lr){4-4} \cmidrule(lr){5-5}
    & \textbf{GPU (MB)} & \textbf{RAM (MB)} & \textbf{Latency (s)} & \textbf{Time / Epoch (s)} \\
    \midrule
    \textbf{BGRL}      & 34,520 & 45,158.4  & 198.95 & 576.93 \\
    \textbf{GraphMAE}  & 15,254 & 41,779.2  & 234.92 & 587.75 \\
    \textbf{GraphMAE2} & 27,400 & 52,019.2  & 179.47 & 586.39 \\
    \midrule
    \textbf{DQGML} & \textbf{11,466} & \textbf{33,280.0} &  \textbf{151.19} & \textbf{535.65} \\
    \bottomrule
  \end{tabular}
  }
  \vspace{-1ex}
  \caption{Resource Consumption and Efficiency Comparison on ogbn-products. We set 2048 as the batch size.}
  \label{tab:resource_ogbn_products}
  \vspace{-3ex}
\end{table}

\subsection{Scalability and Efficiency -- RQ2}
To further verify the scalability of DQGML, we statistically analyzed the resource consumption during the training and inference phases on the Ogbn-products dataset with millions of nodes. The results are shown in Table ~\ref{tab:resource_ogbn_products}. While maintaining the performance advantages shown in Table ~\ref{tab:1}, DQGML achieved the best results in all resource metrics. Compared to the best baselines for the corresponding metrics, DQGML reduced peak GPU memory and CPU memory by 24.8\% and 20.3\%, respectively, and shortened the full graph representation generation time and training time per round by 15.8\% and 7.2\%, respectively. This is mainly due to the dual prototype memory, which uses node-prototype interactions instead of dense node comparisons, so the additional computation increases linearly with the number of sampled nodes, enabling scaling to millions of nodes while maintaining low resource consumption.

\begin{table}[!t]
    \centering
    \resizebox{\linewidth}{!}{
    \begin{tabular}{cccccccc}
        \toprule
        \multirow{2}{*}[-0.5ex]{\bf Variants} & \multicolumn{3}{c}{\bf Cora} & \phantom{a}
        & \multicolumn{3}{c}{\bf Citeseer}\\
        \cmidrule{2-4} \cmidrule{6-8}
        & ACC &  MF1  & NMI & & ACC & MF1 & NMI\\
        \midrule
        {\bf \shortstack{w/o memory}} & 82.08 & 80.36 &  50.71& & 68.78 & 62.06 & \underline{26.41}\\
        {\bf \shortstack{w/o content}} & 82.98 & 80.66 &  52.19 & & 69.42 & 62.61 & 31.53\\
        {\bf \shortstack{w/o structure}} & 83.10 & 80.84 & 52.01 & & 70.80 & 63.51 & 29.70\\
        {\bf \shortstack{w/o predictor}} & 83.12 & 81.06 & 49.57 & & 69.44 & 63.26 & 17.12\\
        {\bf \shortstack{w/o balance}} & 83.22 & 81.43 & 50.70 & & 69.25 & 62.67 & 24.37\\
        {\bf \shortstack{w/o orth.}} & 83.18 & 81.17 & 51.76 & & 69.89 & 62.94 & 30.39\\
        {\bf \shortstack{w/o fusion}} & \underline{83.41} & \underline{81.89} & \underline{52.28} & & \underline{71.66} & 64.22 & \underline{35.50}\\
        {\bf \shortstack{w/o s.query}} & 83.07 & 81.09 & 51.25 & & 71.12 & \underline{64.25} & 34.77\\
        \midrule
        {\bf \shortstack{DQGML}} & \textbf{84.25} & \textbf{82.94} & \textbf{54.68} & & \textbf{72.29} & \textbf{65.26} & \textbf{36.76}\\
        \bottomrule
    \end{tabular}
    }
    \vspace{-1ex}
    \caption{Performance of the variants on Cora and Citeseer.}
    \label{tab:ablation}
\end{table}

\begin{figure}[!t]
\centering
    \begin{subfigure}[b]{0.49\linewidth}
        \centering
        \includegraphics[width=\linewidth]{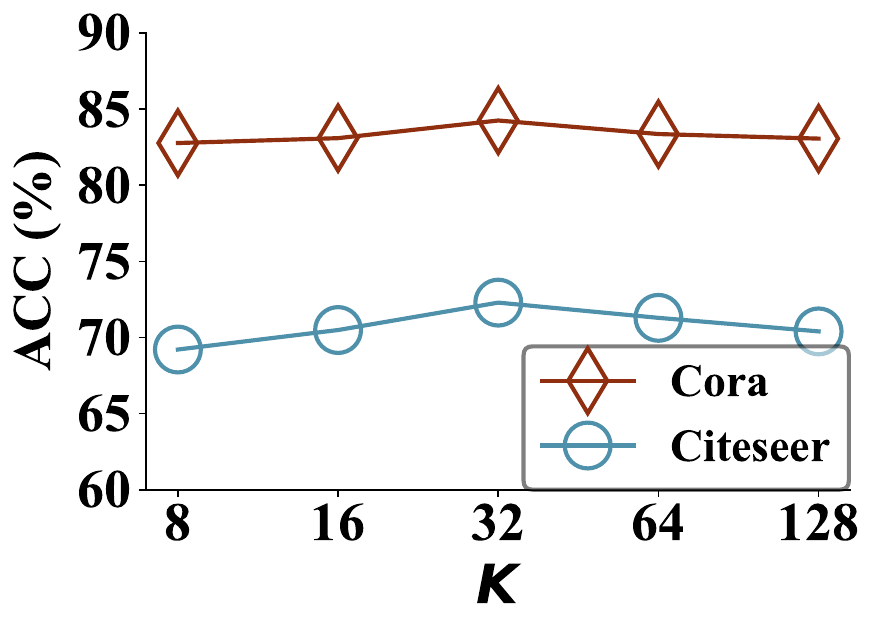}
        \vspace{-3ex}
        \caption{Effect of prototype size $K$.}
        \label{fig:K}
    \end{subfigure}
    \hfill
    \begin{subfigure}[b]{0.49\linewidth}
        \centering
        \includegraphics[width=\linewidth]{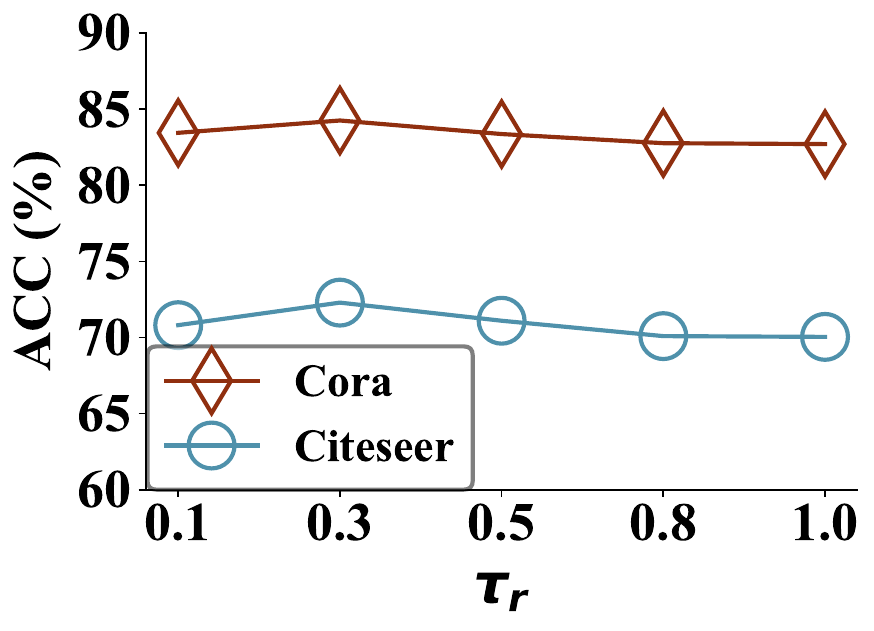}
        \vspace{-3ex}
        \caption{Effect of temperature $\tau_r$.}
        \label{fig:tau}
    \end{subfigure}
    \vspace{-2ex}
    \caption{Hyperparameter analysis on Cora and Citeseer.}
    \vspace{-3ex}
    \label{fig:parameter}
\end{figure}

\subsection{Ablation and Hyperparameter Analysis -- RQ3}

\noindent \textbf{Ablation Study}
To verify the contribution of each component, we conduct ablation studies on Cora and CiteSeer, as reported in Table~\ref{tab:ablation}. The full DQGML consistently outperforms its variants on both datasets. Removing prototype memory causes the largest performance drop, showing its importance in modeling latent group semantics. 
A single prototype is less effective than a dual-prototype approach.
Removing the predictor weakens representation consistency and also degrades performance. In addition, balance constraints help avoid prototype collapse, orthogonal constraints improve the complementarity between content and structural prototypes, while dual-memory fusion and structural queries further integrate semantic and structural information. 
Removing any of these modules therefore leads to performance decline.

\noindent \textbf{Hyperparameter Analysis}
We further study the effects of the prototype number $K$ and temperature $\tau_r$, as shown in Figure~\ref{fig:parameter}. As $K$ increases, performance first improves and then stabilizes, reaching the best result at $K=32$; further increasing $K$ causes a slight decline. For $\tau_r$, the best performance is obtained at $\tau_r=0.3$, while overly small or large values both reduce performance. Overall, DQGML remains stable across a broad parameter range, indicating good robustness.

Due to space limitations, the ablation results on structural query types and the complete hyperparameter settings for all datasets are provided in Appendix~B.

\section{Conclusion}
This paper presents DQGML, a dual-query graph memory learning framework for graph self-supervised learning. To address the insufficient modeling of group structures in existing methods, DQGML introduces dual prototype memories for content and structure, and retrieves latent group knowledge through node-adaptive queries. It further adopts a zero-initialized gated residual fusion strategy to progressively inject memory responses into node representations, reducing the interference of random memory projections at early training stages. 
Experimental results on multiple benchmark datasets demonstrate that DQGML effectively improves node representation quality and achieves stable gains in node classification and community detection tasks.

\section*{Acknowledgments}
This work was supported by the Natural Science Foundation of China 62272170.
Mingsong Chen is the corresponding author (mschen@sei.ecnu.edu.cn).


\bibliography{aaai2027}


\end{document}